\documentclass[11pt]{article}
\usepackage[preprint]{acl}
\usepackage{microtype}
\usepackage{graphicx}
\usepackage{booktabs}
\usepackage{amsmath}
\usepackage{multirow}
\usepackage{tikz}
\usetikzlibrary{positioning,arrows.meta,fit,calc}
\usepackage[english]{babel}
\usepackage{fontspec}
\newfontfamily\sindhifont{Amiri}[Script=Arabic,Extension=.ttf,UprightFont=*-Regular,BoldFont=*-Bold,ItalicFont=*-Italic,BoldItalicFont=*-BoldItalic]
\newcommand{\sd}[1]{\mbox{\beginR{\sindhifont #1}\endR}}

\newcommand{\sysname}{Sindhi-Jev}

\title{When the Shape Is Right but the Dots Are Wrong:\\A Small Verifier and a Real Benchmark for Sindhi OCR Errors}

\author{Arsalan Kaleem \\
  Shaikh Ayaz University \\
  Shikarpur, Sindh, Pakistan \\\And
  Muhammad Kaif \\
  Shaikh Ayaz University \\
  Shikarpur, Sindh, Pakistan \\\AND
  Kaleemullah Soomro \\
  Shaikh Ayaz University \\
  Shikarpur, Sindh, Pakistan \\\And
  Muhammad Talha \\
  University of Milano-Bicocca \\
  Milan, Italy \\}

\begin{document}
\maketitle

\begin{abstract}
Many Sindhi letters differ only by their dots, as in \sd{ب ٻ ڀ پ} or \sd{ن ڻ}. OCR engines often read the shape correctly and the dots wrongly, and many such errors still produce valid words that a spell checker cannot flag. We present \sysname{}, a 7.1M-parameter verifier that compares a scanned word crop with a rendering of its OCR text and scores both the whole text and every letter. It is trained only on synthetic data, with negatives drawn from a dot-confusion set reviewed by a native speaker, including real-word swaps. We also release a real benchmark: 336 hand-labelled word crops from 13 printed Sindhi sources (1872--2025), each read by five Tesseract models, labelled letter by letter and frozen before a single evaluation. On this benchmark \sysname{} reaches AUROC 0.884 on all errors and 0.935 on dot errors. This matches a 2B-parameter general OCR verifier (0.885 and 0.879) at 1/280 of its size, and beats OCR confidence, agreement between engines and a text-only checker, with paired confidence intervals above zero. Ablations on the real scans show that every component helps, although two of them looked unnecessary on synthetic data. We also report what does not work: \sysname{} fails on full text lines, and selecting among OCR engines by its score does not beat the best single engine.
\end{abstract}

\section{Introduction}

Sindhi is written in a Perso-Arabic script with 52 letters, many of which share a skeleton and differ only in the number and position of their dots: \sd{ب}, \sd{ٻ}, \sd{ڀ} and \sd{پ} are one shape with one, two (stacked), four and three dots below; \sd{ن} and \sd{ڻ} differ by a small mark above; \sd{د}, \sd{ڏ} and \sd{ڌ} by dots above. Printed Sindhi books, newspapers and archives are being digitised with general-purpose OCR engines, and these engines still perform poorly on many non-Latin scripts \citep{glotocr2026,arabic-htr-gap2026}. A wrong dot changes the word, and often into another valid word. Such \emph{real-word errors} are invisible to dictionary-based checking \citep{kukich1992techniques}, so the usual remedy is a person reading every line.

A natural way to catch these errors is to look at the image and the text together: render the OCR text and ask whether the scan looks like the rendering. The idea is old \citep{medina1999patent} and has recently been scaled up in large verifiers such as MiniCPM-OCR Jev, a 2B-parameter model for Chinese and English \citep{minicpm-ocr-jev}, and OCR-EDR, which also localises and repairs errors in formula-rich documents \citep{ocr-edr2026}. It is not known whether this works for a low-resource Perso-Arabic script whose errors are concentrated in small marks, whether a small script-specific model can match a large general one, or how such checkers compare with the cheap signals a digitisation project already has: the engine's own confidence, agreement between engines, and a language model over the text.

We address these questions with four contributions:
\begin{itemize}
\item A real Sindhi OCR error benchmark: 336 word crops and 74 line crops from 13 printed sources spanning 1872--2025, read by five Tesseract models (and two EasyOCR models in an addendum), labelled per code point by a native speaker, checked by a blind relabel, and frozen before one final evaluation (\S\ref{sec:bench}).
\item \sysname{}, a 7.1M-parameter render-and-verify model that outputs a probability that the text is wrong and one for every letter, trained only on synthetic data built from a native-reviewed dot-confusion set with real-word swaps (\S\ref{sec:model}).
\item A single, pre-specified comparison with OCR confidence, engine voting, a text-only checker and MiniCPM-OCR Jev zero-shot, with paired bootstrap confidence intervals and ablations measured on the real scans (\S\ref{sec:results}).
\item Negative results: \sysname{} fails on full lines, and its scores do not select better text than the best single engine (\S\ref{sec:neg}).
\end{itemize}
The code, the model and the benchmark labels are publicly released.\footnote{Code, model and labels: \url{https://github.com/ArsalanKaleem/sindhi-JEV}; archived at \url{https://doi.org/10.5281/zenodo.24544095}; demo: \url{https://huggingface.co/spaces/ArsalanKaleem/sindhijev}.}

\section{Related Work}

\paragraph{Render-and-verify OCR checking.} Comparing a scan with a bitmap regenerated from the recognised text is a decades-old idea \citep{medina1999patent}. MiniCPM-OCR Jev \citep{minicpm-ocr-jev} scores an OCR candidate against its image and a rendering with a 2B model, giving one score per candidate and no localisation; it is trained for Chinese and English. OCR-EDR \citep{ocr-edr2026} compares the source image, the OCR prediction and its rendering to localise and repair errors, with a focus on formulas and formula-rich text. We test the same idea at 7M parameters on a script where errors are mostly dots, and we compare it with cheap baselines that these works do not report.

\paragraph{Post-OCR error detection.} Most post-OCR work operates on text alone, using language models, dictionaries and engine confidence \citep{nguyen2021survey}; ConfBERT combines text with OCR confidence \citep{confbert2024}. For Arabic, \citet{kissos2016ocr} correct OCR errors with a learned classifier that combines a weighted confusion matrix and a shallow language model. Text-only methods are weakest on real-word errors \citep{kukich1992techniques}, which is exactly where dot errors concentrate.

\paragraph{Arabic-script and Sindhi OCR.} OCR models still struggle with most scripts beyond a few high-resource ones \citep{glotocr2026}, and handwritten text recognition performs worse on Arabic-script data than on Latin-script data \citep{arabic-htr-gap2026}; Urdu newspapers in Nastaliq remain hard for both OCR engines and large language models \citep{urdu-newspaper2025}. Sindhi OCR research has focused on recognition itself, including ligature segmentation \citep{soomro2018sindhi,goel2026ligature}, and Sindhi NLP has work on word segmentation \citep{ali2024sindhi}, but we found no dataset of Sindhi OCR errors and no OCR verifier for Sindhi.

\paragraph{Synthetic training data.} Rendering text with fonts and degradations is a standard way to train text recognisers without labelled images \citep{jaderberg2014synthetic}; we use it to generate both the scans and the errors.

\section{Dot Confusions in Sindhi}
\label{sec:confusion}

We built a confusion set of letter pairs that differ mainly by dots or small marks, grouped by shared skeleton (e.g.\ the \sd{ب} family, \sd{ن}/\sd{ڻ}, \sd{ج}/\sd{ڄ}, \sd{د}/\sd{ڏ}/\sd{ڌ}). A native Sindhi speaker reviewed all 115 candidate pairs and kept 102: 97 dot-confusion pairs in 18 groups, rated high (65) or medium (32) likelihood, and 5 pairs of encoding variants. Encoding variants are different Unicode code points for what readers see as the same letter (\sd{ه}/\sd{ھ}/\sd{ہ}, \sd{ي}/\sd{ی}, \sd{ڪ}/\sd{ک}/\sd{ك}); they are tagged but not counted as errors in our main metrics. The reviewer rejected 13 pairs (e.g.\ \sd{ف}/\sd{ق}).

\section{A Real Sindhi OCR Error Benchmark}
\label{sec:bench}

\paragraph{Sources and crops.} We collected page scans from 14 openly accessible printed Sindhi sources and excluded one; the remaining 13 span 1872--2025 and three strata: historical prints (1872--1873), printed books and periodicals (1923--2002), and born-digital documents (2020--2025). Crops were cut at ink gaps inside Tesseract line regions, so that no letter is cut. Of 471 word crops (1--4 words), 336 were usable after labelling; 76 were illegible, 40 were badly cut, 18 were not Sindhi, and one had no readable text. The usable crops are 229 printed, 77 born-digital and 30 historical. We also cut 80 full-line crops, of which 74 were usable.

\paragraph{Candidates.} Each crop was read by five Tesseract models \citep{smith2007tesseract}: Sindhi, Urdu, Arabic, Persian and the Arabic-script model, giving 1,680 word-level and 370 line-level OCR outputs. In an addendum we add two EasyOCR models \citep{easyocr} (Urdu and Persian), for 2,352 word-level outputs.

\paragraph{Labels.} A native speaker typed the gold text of each crop from the image. Labels for every OCR output are derived by aligning it with the gold text: each code point is marked correct or wrong, and an output is wrong if any code point is wrong. Encoding-variant substitutions are excluded from the main labels, and positions the annotator marked as ambiguous are excluded from letter metrics. Under these labels 1,243 of the 1,680 word outputs (74\%) are wrong, and 353 of the 370 line outputs are wrong.

\paragraph{Consistency and freezing.} A random 10\% of the crops was relabelled blind by the same annotator after seven days (words, 34 crops) and five days (lines, 8 crops). Counting encoding variants as the same letter, agreement on which outputs are wrong was $\kappa=0.77$ (words, 170 outputs) and $\kappa=1.00$ (lines, 40 outputs), with letter-mark F1 of 0.94 and 0.92; most remaining differences were optional vowel marks and punctuation. All benchmark files were then frozen with SHA-256 hashes; the evaluation script refuses to run on changed files, and every access is logged. The final evaluation was run once per set; one run crashed in data preparation before any score was computed and was repeated, as recorded in the log.

\section{The Verifier}
\label{sec:model}

\begin{figure}[t]
\centering
\resizebox{\columnwidth}{!}{%
\begin{tikzpicture}[font=\footnotesize, node distance=4mm, box/.style={draw, rounded corners=2pt, align=center, inner sep=3pt}, >={Stealth[length=1.6mm]}]
\node (scan) {\includegraphics[height=7mm]{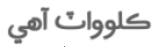}};
\node[below=1mm of scan] (sl) {scan crop};
\node[below=3mm of sl] (rend) {\includegraphics[height=7mm]{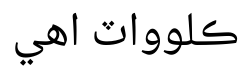}};
\node[below=1mm of rend] (rl) {OCR text, rendered};
\node[box, right=6mm of scan, yshift=-3mm] (e1) {CNN\\encoder};
\node[box, right=6mm of rend, yshift=-3mm] (e2) {CNN\\encoder};
\node[box, right=7mm of $(e1)!0.5!(e2)$, minimum height=17mm] (dec) {Transformer\\decoder\\[2pt]\scriptsize[CLS] + one\\\scriptsize query per letter};
\node[box, right=5mm of dec, yshift=4mm] (o1) {$p(\text{text wrong})$};
\node[box, right=5mm of dec, yshift=-4mm] (o2) {$p(\text{letter wrong})$};
\draw[->] (scan.east) -- (e1.west |- scan.east);
\draw[->] (rend.east) -- (e2.west |- rend.east);
\draw[->] (e1) -- (dec);
\draw[->] (e2) -- (dec);
\draw[->, dashed] ([yshift=-1mm]e2.south) -- ++(0,-4mm) -| node[pos=0.25, below=1pt, font=\scriptsize] {render tokens under each letter} (dec.south);
\draw[->] (dec) -- (o1);
\draw[->] (dec) -- (o2);
\end{tikzpicture}}
\caption{\sysname{}. The scan and a rendering of the OCR text are encoded separately; each letter query starts from the render tokens under that letter.}
\label{fig:model}
\end{figure}

\paragraph{Inputs.} The input is a word crop and an OCR text. The text is rendered with HarfBuzz in Noto Naskh Arabic, which also gives the horizontal extent of every code point in the rendering. Both images are scaled to a height of 48 pixels.

\paragraph{Architecture.} Two CNN encoders (four residual blocks, 32 to 256 channels) reduce each image to three rows and a width stride of four, and project every column to a 256-dimensional token. A four-layer transformer decoder \citep{vaswani2017attention} (8 heads, feed-forward size 1,024) attends to the scan and render tokens. Its queries are a sequence token and one token per code point of the OCR text; each letter query is the character embedding plus a position encoding plus a projection of the mean render tokens within that letter's extent (\emph{character-aligned pooling}), so that it knows where its letter is drawn. Two heads give the probability that the text is wrong and that each letter is wrong (Figure~\ref{fig:model}). The model has 7.1M parameters and scores a word crop in about 20\,ms on a laptop CPU.

\paragraph{Synthetic training data.} Training text is 1--4-word spans from Sindhi Wikipedia, split by sentence hash into training, validation and test (90/5/5\%). Scans are the true text rendered in one of nine open-licence Arabic-script fonts (Naskh, sans and display styles) and degraded with skew, paper texture, ink spread, blur, noise, JPEG compression and page effects (slivers of neighbouring lines, bleed-through, stretching, uneven lighting and binarisation). Candidates are correct in half of the examples; the rest have a dot swap from the confusion set (20\% of all examples), a \emph{real-word swap} that turns the word into another word of the training lexicon (15\%), a random substitution (7\%), a deletion (4\%) or an insertion (4\%). A corrupted candidate whose rendering is pixel-identical to the truth in the scan font is relabelled correct. Labels are per code point, as in the real benchmark. Fonts are split three ways: nine for training, one (Mirza) for model selection, and two (Harmattan, Noto Kufi Arabic) only for the final synthetic test.

\paragraph{Training and selection.} The loss is binary cross-entropy on the sequence label plus binary cross-entropy on the letter labels (positive weight 5). We train for 60,000 steps with batch size 128, AdamW \citep{loshchilov2019decoupled} (learning rate $5\times10^{-4}$, weight decay 0.05, 1,000 warm-up steps, cosine decay) and mixed precision on one T4 GPU (9.7 hours). A rule fixed before training chose between a first model trained on five fonts without page effects and the reported model: the second replaced the first only if its AUROC on the unseen validation font was higher (0.9997 vs 0.9834). We report the final checkpoint, not the best one. The whole project used about 34 T4 GPU hours.

\section{Experimental Setup}
\label{sec:setup}

\paragraph{Baselines.} All methods score the same OCR outputs. (a) \textbf{OCR confidence}: one minus the engine's confidence. (b) \textbf{Voting}: disagreement between an output and the other engines' outputs for the same crop. (c) \textbf{Text-only}: a bidirectional character 5-gram language model with Witten--Bell smoothing \citep{witten1991zero} trained on the Wikipedia training split, plus dictionary features, combined by logistic regression fitted on the synthetic validation sets. (d) \textbf{MiniCPM-OCR Jev} \citep{minicpm-ocr-jev}, used as released (zero-shot, 16-bit floats on a T4). Its own renderer does not handle right-to-left text, so we give it our renderings through its score-only interface; it reproduced the reference scores of its bundled examples to within 0.005.

\paragraph{Metrics.} The main metric is the area under the ROC curve (AUROC) for ranking wrong outputs above correct ones \citep{hanley1982meaning}. Confidence intervals come from a bootstrap \citep{efron1994introduction} over crops (2,000 resamples), and differences between methods are paired on the same outputs. We also report subsets with only dot errors (358 wrong outputs) and only real-word errors (239), top-1 localisation (whether the most suspicious letter of a wrong output is a wrong one), letter F1 and expected calibration error \citep{guo2017calibration}. Every threshold comes from synthetic validation data; nothing is tuned on the real benchmark.

\section{Results}
\label{sec:results}

\begin{table}[t]
\centering\small
\begin{tabular}{lcc}
\toprule
Method & test\_font & test\_font\_hard \\
\midrule
\sysname{} (7M) & \textbf{0.9974} & \textbf{0.9985} \\
Text-only checker & 0.9521 & 0.8458 \\
MiniCPM-OCR Jev (2B) & -- & 0.8801 \\
\bottomrule
\end{tabular}
\caption{AUROC on synthetic test sets in two fonts never used in training or selection. \textit{hard}: half correct, half real-word dot swaps.}
\label{tab:synth}
\end{table}

\paragraph{Synthetic data.} On the unseen test fonts (Table~\ref{tab:synth}), \sysname{} is near ceiling, and the gap to the text-only checker is largest on real-word swaps (+0.153, paired 95\% CI [+0.136, +0.169]), where text alone has little to go on. Synthetic results are an upper bound; the real benchmark is the test.

\begin{table}[t]
\centering\small
\setlength{\tabcolsep}{4pt}
\resizebox{\columnwidth}{!}{%
\begin{tabular}{lccc}
\toprule
Method & All & \sysname{} $-$ method & Dot \\
\midrule
\sysname{} (7M) & \textbf{0.884} & & \textbf{0.935} \\
MiniCPM-OCR Jev (2B) & \textbf{0.885} & $-$0.001 [$-$0.038, +0.037] & 0.879 \\
OCR confidence & 0.835 & +0.049 [+0.014, +0.083] & 0.817 \\
Engine voting & 0.819 & +0.065 [+0.030, +0.100] & 0.813 \\
Text-only checker & 0.714 & +0.170 [+0.130, +0.212] & 0.705 \\
\bottomrule
\end{tabular}}
\caption{AUROC on the real benchmark: 336 word crops, five Tesseract models (1,680 outputs). Brackets: paired crop-clustered bootstrap 95\% CI. \textit{Dot}: correct outputs vs outputs with a dot error (358).}
\label{tab:real}
\end{table}

\paragraph{Real word crops.} Table~\ref{tab:real} gives the main result. \sysname{} beats OCR confidence, engine voting and the text-only checker, with paired intervals above zero, and is level with the 280 times larger MiniCPM-OCR Jev. On dot errors \sysname{} scores 0.935 (95\% CI [0.908, 0.957]) against 0.879 [0.842, 0.911] for Jev; these intervals are per method, not paired. With the two EasyOCR engines added (2,352 outputs) the picture holds: \sysname{} 0.896 and Jev 0.898 overall, 0.940 and 0.883 on dot errors. On real-word errors \sysname{} (0.842) and Jev (0.848) are close, and the text-only checker is at chance (0.453), as expected.

\begin{table}[t]
\centering\small
\setlength{\tabcolsep}{4pt}
\resizebox{\columnwidth}{!}{%
\begin{tabular}{lcc}
\toprule
Removed component & Real & \sysname{} $-$ variant \\
\midrule
nothing (shorter training) & 0.866 & +0.018 [$-$0.002, +0.039] \\
scan image & 0.747 & +0.137 [+0.097, +0.174] \\
per-letter head and loss & 0.766 & +0.118 [+0.078, +0.157] \\
character-aligned pooling & 0.796 & +0.088 [+0.054, +0.125] \\
rendered candidate & 0.822 & +0.062 [+0.036, +0.090] \\
real-word swaps in training & 0.823 & +0.061 [+0.034, +0.087] \\
\bottomrule
\end{tabular}}
\caption{Ablations on the real word crops (AUROC, five engines). Each variant is trained with the same recipe for 16,000 steps; brackets are paired 95\% CIs against the full model.}
\label{tab:abl}
\end{table}

\paragraph{Ablations.} Each variant removes one component and is trained for 16,000 steps (Table~\ref{tab:abl}). Removing the scan image reduces \sysname{} to little more than a text model (0.747), and removing the per-letter head also hurts the sequence decision (0.766): learning \emph{where} the text is wrong helps decide \emph{whether} it is wrong. The rendered candidate and the character-aligned pooling are a warning about synthetic evaluation: on the synthetic test fonts removing them changed AUROC by less than 0.005, but on real scans they are worth 0.062 and 0.088.

\paragraph{Letters, calibration and review cost.} For 84\% of wrong outputs, the letter \sysname{} finds most suspicious is a wrong one (95\% for dot errors). Its full set of flagged letters is less precise (letter F1 0.47; 0.59 on dot errors), below engine voting (0.66). Expected calibration error on the real words is 0.118, so the scores are better used for ranking than as probabilities. Because 74\% of the real outputs are wrong, reviewing the 10\% that a method ranks highest can catch at most 13.5\% of the errors; \sysname{} (13.3\%), Jev (13.1\%) and OCR confidence (13.0\%) all approach this ceiling.

\section{What Does Not Work}
\label{sec:neg}

\paragraph{Full lines.} On the 74 line crops \sysname{} is at chance (AUROC 0.458, 95\% CI [0.289, 0.616]), while Jev scores 0.910 (paired difference $-$0.451 [$-$0.625, $-$0.291]). Only 17 of the 370 line outputs are fully correct, so the estimate is noisy, but the failure is clear. \sysname{} was trained on crops of one to four words; full lines exceed its training lengths and widths. Line-level training is the obvious next step.

\paragraph{Choosing between engines.} Keeping, for each crop, the output \sysname{} trusts most gives a character error rate of 0.215, worse than always using the Sindhi Tesseract model (0.181); an oracle would reach 0.131. The scores tell a reviewer where to look better than they choose the text to keep.

\paragraph{Repairing dots.} Trying the confusion partners of the most suspicious letters and keeping a change only if the score drops by a margin chosen on synthetic validation fixes 980 of 1,000 real-word swaps in the training fonts and 869 of 1,000 in unseen fonts, while breaking 1--2 correct texts in 2,000. We have not measured repair on real scans, which would need a new pre-registered evaluation.

\section{Conclusion}

A 7M-parameter, script-specific verifier trained only on synthetic data detects OCR errors in real Sindhi word crops as well as a 2B general verifier, and detects dot errors better, while a text-only checker cannot see the real-word errors that dots create. The real benchmark, the confusion set and the negative results on lines and engine selection are, to our knowledge, the first of their kind for Sindhi.

\section*{Limitations}

\begin{itemize}
\item \textbf{One annotator.} The gold text, the confusion-set review and the blind relabel were all done by one native speaker, so the agreement figures measure consistency, not inter-annotator agreement.
\item \textbf{Scope.} \sysname{} works on crops of one to four printed words in Naskh-style type. It fails on full lines and is untested on handwriting and Nastaliq.
\item \textbf{Benchmark size and composition.} 336 word crops from 13 sources is small; confidence intervals on subsets are wide, and the line result rests on 17 correct outputs. The engines are mostly Tesseract models, and 74\% of their outputs are wrong, which limits what review-cost analyses can show.
\item \textbf{Baseline setup.} We gave MiniCPM-OCR Jev our own renderings because its renderer does not support right-to-left text; its own rendering might behave differently. It was used zero-shot, without Sindhi training.
\item \textbf{Batching.} Batch normalisation makes a crop's score depend slightly on padding from other crops in a batch. All reported numbers use batches of 64; on the synthetic test sets this changes AUROC by at most 0.0001. The released tool scores one crop at a time.
\item \textbf{Novelty.} Our search for prior Sindhi OCR error datasets was not exhaustive.
\end{itemize}

\section*{Ethics Statement}

The training text is Sindhi Wikipedia (CC BY-SA). The real benchmark uses openly accessible scans; we release the gold text, labels and crop coordinates for every source, but not the scan images, because several sources do not allow redistribution. The data contain no personal information. All annotation was done by an author. The project used about 34 hours of a single T4 GPU.

\bibliography{refs}

\end{document}